\documentclass[11pt]{article}
\PassOptionsToPackage{table}{xcolor}
\usepackage[preprint]{acl}
\usepackage{times,latexsym,booktabs,graphicx,xcolor,colortbl}
\usepackage[T1]{fontenc}
\usepackage[utf8]{inputenc}
\usepackage{microtype}

\definecolor{ink}{HTML}{19354B}
\definecolor{focus}{HTML}{E1F2EF}

\title{Does GPT-6.3 Astra End the Era of\\
Task-Specific Models in Medical Imaging?\\
\large  An
Empirical Study Across Multiple Tasks and Datasets}
\author{Bangwei Guo\textsuperscript{1} \quad Guoning Zhang\textsuperscript{1} \quad Yang Zhou\textsuperscript{1} \quad Difei Gu\textsuperscript{1}\\[1pt]
  \textbf{Jiaojiao Han\textsuperscript{2} \quad Wujiang Xu\textsuperscript{1} \quad Leon Axel\textsuperscript{3} \quad Dimitris Metaxas\textsuperscript{1}}\\[4pt]
  \normalsize\textsuperscript{1}Rutgers University \quad
  \textsuperscript{2}University of California San Diego \quad
  \textsuperscript{3}New York University\\[2pt]
  \normalsize\href{mailto:bangwei.guo@rutgers.edu}{\texttt{bangwei.guo@rutgers.edu}}}
\hypersetup{pdftitle={Does GPT-6.3 Astra End the Era of Task-Specific Models in Medical Imaging? An Empirical Study Across Multiple Tasks and Datasets},
  pdfauthor={Bangwei Guo, Guoning Zhang, Yang Zhou, Difei Gu, Jiaojiao Han, Wujiang Xu, Leon Axel, Dimitris Metaxas}}
\begin{document}
\maketitle
\begin{abstract}
Medical image analysis has long relied on specialist models developed for individual tasks. The emergence of increasingly capable general-purpose multimodal large language models (MLLMs), such as \mbox{GPT-6.3 Astra}, raises a fundamental question: \emph{Do we still need task-specific models in medical imaging?} To investigate this question, we conduct a large-scale, multi-dataset empirical study across 19 public datasets and a private clinical cohort, comparing GPT-6.3 Astra with 41 medical baselines across multimodal question answering, radiology report generation, image classification, and segmentation. Without task-specific fine-tuning, Astra demonstrates remarkable capabilities across all four tasks, outperforming several medical MLLMs and competing with specialized models. Perhaps most surprisingly, Astra can directly generate anatomical contours, approaching the best specialists on several large organs and surpassing multiple dedicated segmentation models. This capability also extends to previously unreleased clinical data. Although specialists retain considerable advantages in classification and fine-grained segmentation, our findings suggest that general-purpose MLLMs are beginning to overcome the long-standing barriers to medical image analysis without explicit task-specific training, opening new possibilities for the development of medical AI.

\end{abstract}
\begin{figure*}[t]
  \centering
  \includegraphics[width=\textwidth]{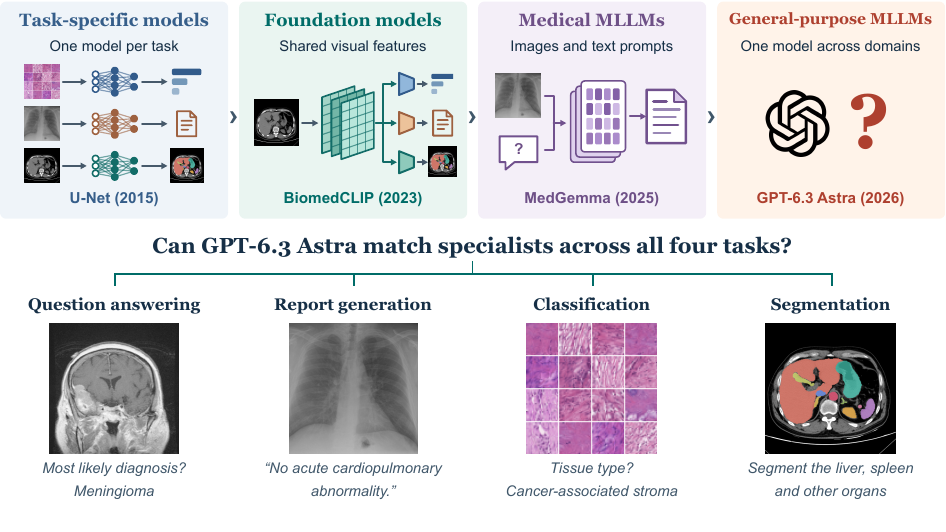}
  \caption{\textbf{From medical imaging specialists to a single generalist?} The top row illustrates four approaches to medical image analysis, with a representative model and its year of introduction for each. The bottom row shows the four tasks we use to test whether GPT-6.3 Astra can match specialists without additional training.}
  \label{fig:concept}
\end{figure*}

\section{Introduction}
\looseness=1 The ability of a single general-purpose model to solve problems across diverse scientific disciplines has long been a central aspiration of artificial intelligence. Large language models (LLMs) have brought this aspiration closer to reality. General-purpose models such as GPT have demonstrated remarkable capabilities in mathematics, theoretical physics, and computational biology, contributing to mathematical proofs, the discovery of new physical results, and the analysis of complex biological systems~\citep{huang2025winning,guevara2026single,uehara2026gpt}. In medical imaging, however, the sensitive nature of clinical data, stringent privacy regulations, and the substantial expertise required for medical annotation have limited the availability of large-scale, publicly accessible training datasets \citep{kaissis2020secure,moor2023foundation}. These constraints have historically favored task-specific models and medical foundation models trained on carefully curated, domain-specific datasets \citep{isensee2021nnu,ma2024segment,guo2026unipro}. Consequently, despite their remarkable capabilities across other scientific disciplines, general-purpose multimodal large language models (MLLMs) have historically struggled to achieve performance comparable to that of specialized models in medical imaging \citep{jiang2025gpt}.

This performance gap, however, has begun to narrow. Frontier MLLMs have demonstrated substantial improvements in medical image interpretation, even without task-specific training~\citep{callaghan2026medical}. In particular, GPT-6.3 Astra~\citep{openai2026astra} has demonstrated strong performance across multiple imaging modalities, including radiography, computed tomography (CT), and magnetic resonance imaging (MRI)~\citep{bekhit2026radaibench}. These developments raise the intriguing possibility that a single general-purpose MLLM could perform a wide range of medical imaging tasks traditionally addressed by independently trained specialist models. However, it remains unclear how well GPT-6.3 Astra performs across diverse medical imaging tasks and to what extent it can match or even surpass models specifically trained for these tasks. More fundamentally, as general-purpose MLLMs continue to advance, \emph{do we still need task-specific models in medical imaging?}

To address these questions, we conduct a large-scale, multi-center, multi-task empirical study of GPT-6.3 Astra across 19 public datasets and an external clinical cohort. As shown in Figure~\ref{fig:concept}, we evaluate four medical imaging tasks, including multimodal question answering, report generation, image classification, and anatomical and lesion segmentation. These tasks cover a diverse range of imaging modalities, anatomical regions, and clinical applications, requiring varying degrees of visual understanding, clinical reasoning, and spatial precision. We systematically compare GPT-6.3 Astra with task-specific models, medical foundation models, and medical MLLMs without additional training or fine-tuning. We further conduct controlled ablation studies to investigate the extent to which GPT-6.3 Astra relies on visual information when performing medical reasoning tasks.

\setcounter{dbltopnumber}{1}
\newcommand{\OverviewRows}{\textbf{Visual QA} & MedXpertQA-MM & Images and text & 2,000 questions & Accuracy & 6\\
 & MedThinkVQA & Images and text & 720 cases & Accuracy & 7\\
 & MedFrameQA & Video frames & 2,851 questions & Accuracy & 7\\
\midrule[.35pt]
\rowcolor{focus!30}\textbf{Reporting} & IU X-Ray & Chest X-ray & 590 studies & CheXbert, RadGraph & 8\\
\rowcolor{focus!30} & AMOS-MM & Abdominal CT & 400 scans & GREEN & 3\\
\midrule[.35pt]
\textbf{Classification} & BloodMNIST & Microscopy & 3,421 images & AUROC & 9\\
 & BreastMNIST & Ultrasound & 156 images & AUROC & 9\\
 & ChestMNIST & Chest X-ray & 22,433 images & AUROC & 7\\
 & DermaMNIST & Dermoscopy & 2,005 images & AUROC & 9\\
 & OCTMNIST & Retinal OCT & 1,000 images & AUROC & 9\\
 & OrganAMNIST & Axial CT & 17,778 images & AUROC & 9\\
 & PathMNIST & Histopathology & 7,180 patches & AUROC & 11\\
 & PneumoniaMNIST & Chest X-ray & 624 images & AUROC & 10\\
 & RetinaMNIST & Fundus photos & 400 images & AUROC & 9\\
\midrule[.35pt]
\rowcolor{focus!30}\textbf{Segmentation} & MSD pancreas & Abdominal CT & 248 scans & Dice & 7\\
\rowcolor{focus!30} & MSD spleen & Abdominal CT & 40 scans & Dice & 5\\
\rowcolor{focus!30} & AMOS CT & Abdominal CT & 100 scans & Organ Dice & 11\\
\rowcolor{focus!30} & ACDC & Cardiac MRI & 49 patients & Dice & 5\\
\rowcolor{focus!30} & BUSI-WHU & Breast ultrasound & 816 patient groups & Dice & 4\\
\midrule[.35pt]
\rowcolor{focus!30}\textbf{External validation} & Cardiac MRI & Cine MRI & 14 patients &  Dice & 6\\
}
\begin{table*}[t]
\centering\small
\definecolor{taskteal}{HTML}{28766F}
\definecolor{groupedge}{HTML}{C8DADD}
\renewcommand{\arraystretch}{1.216}
\setlength{\aboverulesep}{0pt}
\setlength{\belowrulesep}{0pt}
\newcommand{\OverviewHead}[1]{\textcolor{ink}{\bfseries #1}}
\newcommand{\OverviewGrid}{\begin{tabular}{>{\color{taskteal}}lllrlc}
\rowcolor{ink!11}
\rule[-.50em]{0pt}{1.72em}\OverviewHead{Task} & \OverviewHead{Dataset} & \OverviewHead{Input} & \OverviewHead{Sample} & \OverviewHead{Key metrics} & \OverviewHead{Baselines}\\
\arrayrulecolor{groupedge}
\OverviewRows
\arrayrulecolor{ink!48}\bottomrule[.65pt]
\end{tabular}}
\setlength{\tabcolsep}{0pt}
\sbox0{\OverviewGrid}
\setlength{\tabcolsep}{\dimexpr(\textwidth-\wd0)/12\relax}
\OverviewGrid
\arrayrulecolor{black}
\caption{\textbf{Evaluation across four tasks, 19 public datasets and one private cohort.}}
\label{tab:overview}
\end{table*}
Our experiments show that GPT-6.3 Astra substantially outperforms the evaluated medical MLLMs in multimodal question answering, with ablation studies further demonstrating the importance of visual information in its reasoning process. In radiology report generation, GPT-6.3 Astra achieves competitive performance in identifying clinical findings. Perhaps most surprisingly, GPT-6.3 Astra demonstrates remarkable capabilities in medical image segmentation by directly generating anatomical contours, even surpassing several specialized segmentation models. This capability also extends to our external cardiac MRI cohort, suggesting that its performance generalizes beyond public benchmarks. Nevertheless, task-specific models retain considerable advantages in image classification and fine-grained anatomical segmentation. Taken together, our findings suggest that while GPT-6.3 Astra does not yet mark the end of task-specific models in medical imaging, it challenges the long-standing assumption that each medical imaging task requires a separately trained model.

\section{Related Work}

The rapid development of MLLMs has motivated growing interest in evaluating their capabilities in medical imaging. Early efforts, such as MultiMedBench, explored the potential of generalist biomedical models across diverse medical imaging tasks \citep{tu2024towards}. Subsequent studies have extended these evaluations to multimodal clinical reasoning, radiology report generation, and spatial understanding \citep{zuo2025medxpertqa,jiang2025gpt,callaghan2026medical,hamdi2026colon, guo2026learning}. Following the recent release of GPT-6.3 Astra, preliminary evaluations have revealed unexpectedly strong capabilities in medical image interpretation \citep{bekhit2026radaibench}. However, systematic evaluations of these emerging capabilities remain limited. Motivated by these early observations, we present one of the first comprehensive empirical studies of GPT-6.3 Astra in medical imaging, examining its competitiveness with established specialist models across tasks ranging from clinical reasoning to pixel-level segmentation.

\section{Experimental Setup}
\label{sec:design}

\subsection{Tasks and Datasets}

We evaluate GPT-6.3 Astra on four medical imaging tasks with different prediction requirements. Multimodal question answering and radiology report generation require models to integrate visual evidence with medical knowledge, while image classification assesses their ability to distinguish clinically relevant visual patterns. Segmentation requires models to delineate anatomical structures and lesions with pixel-level precision. Together, these tasks span a broad spectrum of capabilities, from clinical reasoning to pixel-level spatial understanding.

As summarized in Table~\ref{tab:overview}, our evaluation covers 19 public datasets spanning radiography, computed tomography (CT), magnetic resonance imaging (MRI), ultrasound, histopathology, and retinal imaging~\citep{zuo2025medxpertqa,yao2026medical,yu2026medframeqa,demner2016preparing, ji2024amos, yang2023medmnist,antonelli2022medical,ji2022amos,bernard2018deep,huang2023busi_whu}. To assess generalization beyond public benchmarks, we additionally evaluate these models on a private clinical dataset comprising 380 three-dimensional cine cardiac MRI volumes from 14 patients across the full cardiac cycle. This dataset has never been publicly released, reducing the risk of pretraining data contamination.

\begin{table*}[t]
\centering\small
\setlength{\tabcolsep}{3pt}
\renewcommand{\arraystretch}{1.12}
\newcommand{\QAGrid}{\begin{tabular}{lrlrlr}
\toprule
\multicolumn{2}{c}{\textbf{\color{ink}MedXpertQA-MM}} &
\multicolumn{2}{c}{\textbf{\color{ink}MedThinkVQA}} &
\multicolumn{2}{c}{\textbf{\color{ink}MedFrameQA}}\\
\cmidrule(lr){1-2}\cmidrule(lr){3-4}\cmidrule(lr){5-6}
Model & Acc. (\%) & Model & Acc. (\%) & Model & Acc. (\%)\\
\midrule
MedMO-8B-Next & 42.9 & Claude 4.6 Opus & 57.2 & ClinFusion-32B & \textbf{69.4} \\
MedGemma 27B & 30.0 & Gemini 3 Pro & 55.7 & ClinFusion-8B & 64.3 \\
MedGemma 2-E4B & 28.8 & GPT-5.2 (x-high) & 54.9 & Hulu-Med-32B & 61.6 \\
Hulu-Med-7B & 27.9 & Qwen3.5-397B-A17B & 52.2 & Lingshu-32B & 58.9 \\
Lingshu-7B & 26.3 & Lingshu-32B & 43.2 & Gemini 3 Flash & 53.3 \\
MedGemma 1.5-4B & 22.8 & MedGemma 27B & 31.8 & GPT-5.2 & 52.1 \\
 & & MedGemma 1.5-4B & 29.6 & MedGemma-27B-IT & 49.5 \\
\midrule
\rowcolor{focus}GPT-6.3 Astra & \textbf{91.1} & GPT-6.3 Astra & \textbf{83.6} & GPT-6.3 Astra & 63.7 \\
\bottomrule
\end{tabular}}
\setlength{\tabcolsep}{0pt}
\sbox0{\QAGrid}
\setlength{\tabcolsep}{\dimexpr(\linewidth-\wd0)/12\relax}
\QAGrid
\caption{\textbf{Multimodal question answering accuracy (\%).}
We evaluated GPT-6.3 Astra on all three benchmarks. On MedXpertQA-MM, we tested all six baselines on the same 2,000 questions as Astra.
Baseline scores for MedThinkVQA come from \citet[Table~5]{yao2026medical} and those for MedFrameQA from \citet[Supplementary Table~1]{yuan2026clinfusion}.
Bold marks the highest accuracy in each column.}
\label{tab:qa}
\end{table*}
\subsection{Evaluated Models}

We compare GPT-6.3 Astra with 41 baselines across three groups (Appendix Table~\ref{tab:modelmap}). We count model sizes separately and each variant once across datasets and input resolutions. Table~\ref{tab:qa} also reports five general-purpose models from the literature.

\textbf{Task-specific models (20).} Examples include ResNet for classification~\citep{he2016deep}, CXRMate for report generation~\citep{nicolson2024longitudinal}, and nnU-Net for segmentation~\citep{isensee2021nnu}.

\textbf{Medical foundation models (6).} Representative examples include BiomedCLIP~\citep{zhang2023biomedclip}, CineMA~\citep{fu2025versatile}, and K-PRISM~\citep{guo2026k}.

\textbf{Medical MLLMs (15).} Examples include MedGemma~\citep{sellergren2025medgemma,sellergren2026medgemma} and Lingshu~\citep{xu2025lingshu}, as well as HoloCT~\citep{xie20263d} and M3D-LaMed~\citep{bai2024m3d}, which generate segmentation masks directly.

\subsection{Evaluation Protocol}

For direct comparisons, we use released checkpoints or archived predictions without further training. We match cases, reference annotations, and scoring procedures for each shared prediction target while retaining model-specific preprocessing and inference settings. We identify published baseline scores in the corresponding results sections.

We evaluate GPT-6.3 Astra zero-shot with high reasoning effort and withhold reference annotations during inference. We map predicted contours to the original image grid.
\section{Results}
\label{sec:results}
\subsection{Multimodal Question Answering}
\label{sec:qa}

\paragraph{Comparison with existing models.}
As shown in Table~\ref{tab:qa}, GPT-6.3 Astra achieved 91.1\% accuracy on MedXpertQA-MM~\citep{zuo2025medxpertqa}, more than twice the accuracy of MedMO-8B-Next (42.9\%), the strongest of the six medical MLLMs we evaluated. Astra achieved similar accuracy on reasoning and understanding questions (90.7\% and 92.2\%), whereas MedMO scored below 45\% on both. The published comparisons reveal a more mixed picture. On MedThinkVQA, Astra exceeded the strongest selected baseline, Claude 4.6 Opus, by 26.4 percentage points. On MedFrameQA, it narrowly trailed ClinFusion-8B and fell 5.7 points behind ClinFusion-32B. These comparisons suggest that Astra's lead on clinical questions with still images may not carry over to video-based questions.

\begin{table}[!t]
\centering\small
\setlength{\tabcolsep}{2pt}
\renewcommand{\arraystretch}{1.12}
\newcommand{\QAGrid}{\begin{tabular}{lrrr}
\toprule
\textbf{Input} & \textbf{Xpert} & \textbf{Think} & \textbf{Frame}\\
\midrule
\rowcolor{focus}Original & 91.1 & 83.6 & 63.7\\
No images & 67.4 & 64.9 & 64.8\\
Other images & 65.0 & 70.8 & 62.7\\
Shuffled options & 90.4 & 82.6 & 62.1\\
\bottomrule
\end{tabular}}
\setlength{\tabcolsep}{0pt}
\sbox0{\QAGrid}
\setlength{\tabcolsep}{\dimexpr(\linewidth-\wd0)/8\relax}
\QAGrid
\caption{\textbf{Astra accuracy (\%) under input changes.} Xpert, Think, and Frame denote the three benchmarks in Table~\ref{tab:qa}, respectively.}
\label{tab:extra-controls}
\end{table}
\paragraph{How much does visual information contribute?}
Without images, Astra still answered about two-thirds of the questions correctly on each benchmark (Table~\ref{tab:extra-controls}). Providing the original images improved accuracy by 23.8 percentage points on MedXpertQA-MM and 18.8 points on MedThinkVQA. On MedFrameQA, video frames yielded no clear gain. Medical knowledge and textual reasoning may explain part of Astra's performance. We cannot rule out prior exposure to these public benchmarks during pretraining for any model.
\setcounter{dbltopnumber}{2}
\setlength{\dbltextfloatsep}{12pt plus 2pt minus 2pt}
\setlength{\dblfloatsep}{10pt plus 2pt minus 2pt}
\setlength{\textfloatsep}{12pt plus 2pt minus 2pt}
\captionsetup{skip=6pt}
\subsection{Radiology Report Generation}
\begin{table*}[t]
\centering\small
\renewcommand{\arraystretch}{1.12}
\newcommand{\ReportGrid}{\begin{tabular}{lrrrrlr}
\toprule
\multicolumn{5}{c}{\textbf{\color{ink}IU X-Ray}} &
\multicolumn{2}{c}{\textbf{\color{ink}AMOS-MM}}\\
\cmidrule(lr){1-5}\cmidrule(lr){6-7}
Model & BLEU-4\,$\uparrow$ & ROUGE-L\,$\uparrow$ & CheXbert F1\,$\uparrow$ & RadGraph F1\,$\uparrow$ & Model & GREEN\,$\uparrow$\\
\midrule
CXRMate & 5.44 & 0.238 & 0.239 & 0.180 & Asclepius-Llama3-8B + ViT3D & 0.320\\
CheXagent-8B & 0.244 & 0.101 & 0.215 & 0.0387 & \multicolumn{2}{l}{\footnotesize\href{https://arxiv.org/pdf/2410.08588}{Li et al. (2024)}}\\
CheXOne & 9.19 & 0.284 & 0.308 & 0.292 &  & \\
Lingshu-7B & 8.36 & 0.268 & 0.142 & 0.211 & \href{https://papers.miccai.org/miccai-2025/0316-Paper2261.html}{Baharoon et al. (2025)} & 0.415\\
MedMO-8B-Next & 9.01 & 0.284 & 0.129 & 0.263 &  & \\
MedGemma 1.5-4B & 9.06 & 0.297 & 0.277 & 0.299 &  & \\
MedGemma 2-E4B & 11.7 & 0.296 & 0.127 & \textbf{0.314} & M3 & \textbf{0.439}\\
MedGemma 27B & 5.71 & 0.221 & 0.201 & 0.220 & \multicolumn{2}{l}{\footnotesize\href{https://doi.org/10.1093/bjrai/ubaf011}{Hosseini et al. (2025)}}\\
\midrule
\rowcolor{focus}GPT-6.3 Astra & \textbf{12.6} & \textbf{0.312} & \textbf{0.323} & 0.265 & GPT-6.3 Astra & 0.281\\
\bottomrule
\end{tabular}}
\setlength{\tabcolsep}{0pt}
\sbox0{\ReportGrid}
\setlength{\tabcolsep}{\dimexpr(\linewidth-\wd0)/14\relax}
\ReportGrid
\caption{\textbf{Radiology report generation.} Scores are shown to three significant figures. BLEU-4 ranges from 0 to 100 and all other metrics from 0 to 1. On 590 matched IU X-Ray studies, we report 12-finding CheXbert micro-F1 and full RadGraph F1. On AMOS-MM, we compare Astra on 399 scans with published abdominal GREEN scores. Bold marks the best score per metric.}
\label{tab:iu}
\end{table*}

On IU X-Ray, GPT-6.3 Astra achieved the highest BLEU-4 and ROUGE-L scores, indicating that its reports most closely matched the phrasing of the reference reports (Table~\ref{tab:iu}). Astra also ranked first on CheXbert F1, which measures agreement on the presence of clinical findings. CheXOne and MedGemma 2-E4B both surpassed Astra on RadGraph F1, which also measures whether reports link clinical findings to the same anatomical structures. Astra's advantage in identifying findings thus did not extend to this more detailed assessment.

On AMOS-MM, Astra scored 0.281 on GREEN, below the published scores of all three specialist systems (0.320--0.439). GREEN evaluates how many findings a report correctly captures while penalizing clinically significant errors. Across the two benchmarks, Astra was most competitive in matching the wording and finding labels of chest radiograph reports. Specialist systems retained an advantage when evaluation also accounted for clinical relationships or errors.
\subsection{Image Classification}
\begin{table*}[t]
\centering\small
\renewcommand{\arraystretch}{1.08}
\newcommand{\ClassGrid}{\begin{tabular}{l*{9}{r}}
\toprule
\textbf{\color{ink}Model} & \multicolumn{9}{c}{\textbf{\color{ink}MedMNIST AUROC}\,$\uparrow$}\\
\cmidrule(lr){2-10}
 & Blood & Breast & Chest & Derma & OCT & OrganA & Path & Pneumonia & Retina\\
\midrule
\multicolumn{10}{l}{\textit{Supervised classifiers}}\\
ResNet-18 (28 px) & \textbf{0.998} & \textbf{0.901} & 0.768 & 0.917 & 0.943 & 0.997 & 0.983 & 0.944 & 0.717\\
ResNet-50 (28 px) & 0.997 & 0.857 & 0.769 & 0.913 & 0.952 & 0.997 & \textbf{0.990} & 0.948 & \textbf{0.726}\\
ResNet-18 (224 px) & \textbf{0.998} & 0.891 & \textbf{0.773} & \textbf{0.920} & \textbf{0.958} & \textbf{0.998} & 0.989 & 0.956 & 0.710\\
ResNet-50 (224 px) & 0.997 & 0.866 & \textbf{0.773} & 0.912 & \textbf{0.958} & \textbf{0.998} & 0.989 & \textbf{0.962} & 0.716\\
\midrule
\multicolumn{10}{l}{\textit{Medical foundation models}}\\
BiomedCLIP & 0.566 & 0.596 & 0.550 & 0.495 & 0.634 & 0.549 & 0.565 & 0.623 & 0.505\\
PLIP & -- & -- & -- & -- & -- & -- & 0.688 & -- & --\\
QuiltNet & -- & -- & -- & -- & -- & -- & 0.547 & -- & --\\
\midrule
\multicolumn{10}{l}{\textit{Medical MLLMs}}\\
Lingshu-7B & 0.686 & 0.680 & 0.582 & 0.702 & 0.642 & 0.632 & 0.650 & 0.635 & 0.604\\
MedGemma 1.5-4B & 0.479 & 0.435 & -- & 0.436 & 0.539 & 0.438 & 0.588 & 0.862 & 0.451\\
MedGemma 2-E4B & 0.496 & 0.375 & -- & 0.495 & 0.434 & 0.472 & 0.578 & 0.200 & 0.501\\
MedGemma 27B & 0.519 & 0.463 & -- & 0.563 & 0.559 & 0.491 & 0.637 & 0.829 & 0.414\\
CheXagent-8B & -- & -- & 0.571 & -- & -- & -- & -- & 0.589 & --\\
\midrule
\rowcolor{focus}GPT-6.3 Astra & 0.960 & 0.772 & 0.620 & 0.794 & 0.889 & 0.887 & 0.952 & 0.923 & 0.591\\
\bottomrule
\end{tabular}}
\setlength{\tabcolsep}{0pt}
\sbox0{\ClassGrid}
\setlength{\tabcolsep}{\dimexpr(\linewidth-\wd0)/20\relax}
\ClassGrid
\caption{\textbf{Image classification on nine MedMNIST test sets.} Higher AUROC is better. Bold marks the highest score in each column, including ties at three decimal places. ResNet rows average three checkpoints at the indicated input size. Dashes indicate that no full test result is available.}
\label{tab:class-main}
\end{table*}

GPT-6.3 Astra achieved higher AUROC than the best-performing medical MLLM on eight of the nine MedMNIST datasets (Table~\ref{tab:class-main}). Only Lingshu-7B on RetinaMNIST surpassed Astra. On PathMNIST, Astra also outperformed PLIP and QuiltNet, two encoders specifically developed for histopathology. Yet ResNet consistently outperformed Astra across all nine datasets. The gap between Astra and the best ResNet was smallest on BloodMNIST and PathMNIST (0.038 AUROC on both) and largest on ChestMNIST (0.153).

\begin{table*}[t]
\centering\footnotesize
\renewcommand{\arraystretch}{1.13}
\newcommand{\SegGrid}{\begin{tabular}{lrrrrlrlr}
\toprule
\multicolumn{5}{c}{\textbf{\color{ink}Abdominal CT (MSD)}} &
\multicolumn{2}{c}{\textbf{\color{ink}Cardiac MRI (ACDC)}} &
\multicolumn{2}{c}{\textbf{\color{ink}Breast US (BUSI-WHU)}}\\
\cmidrule(lr){1-5}\cmidrule(lr){6-7}\cmidrule(lr){8-9}
Model & Tissue$\uparrow$ & Mass$\uparrow$ & Whole$\uparrow$ & Spleen$\uparrow$ & Model & Dice$\uparrow$ & Model & Dice$\uparrow$\\
\midrule
nnU-Net & 0.817 & 0.519 & 0.849 & 0.969 & nnU-Net & 0.924 & YOLO26n-seg & 0.627\\
ResEnc-M & 0.819 & \textbf{0.536} & \textbf{0.852} & 0.966 & ResEnc-M & \textbf{0.927} & U-Net++ & 0.466\\
ResEnc-L & \textbf{0.821} & 0.530 & 0.850 & \textbf{0.970} & ResEnc-L & 0.922 & GMS & 0.704\\
UNETR & -- & -- & 0.667 & 0.917 & CineMA & 0.863 & Concept-to-Pixel & \textbf{0.859}\\
Swin UNETR & -- & -- & 0.643 & 0.927 & MONAI U-Net & 0.879 & & \\
TotalSegmentator & -- & -- & 0.760 & 0.966\rlap{\textsuperscript{*}} & & & & \\
SegVol & -- & -- & 0.822 & 0.960\rlap{\textsuperscript{*}} & & & & \\
\midrule
\rowcolor{focus}GPT-6.3 Astra & 0.538 & 0.332 & 0.626 & 0.938 & GPT-6.3 Astra & 0.836 & GPT-6.3 Astra & 0.839\\
\bottomrule
\end{tabular}}
\setlength{\tabcolsep}{0pt}
\sbox0{\SegGrid}
\setlength{\tabcolsep}{\dimexpr(\linewidth-\wd0)/18\relax}
\SegGrid
\caption{\textbf{Segmentation across three imaging modalities (mean Dice $\uparrow$).} Whole combines pancreatic tissue and masses. Dashes indicate models that do not separate these targets. We transferred UNETR and Swin UNETR from BTCV to both MSD datasets without fine-tuning. Bold marks the best score on matched cases. \textsuperscript{*}Spleen scores for TotalSegmentator~\citep[Table~1]{he2025vista3d} and SegVol~\citep[Table~8]{du2024segvol} use different splits and are excluded from rankings.}
\label{tab:seg}
\end{table*}
For classification with a fixed set of labels, the main challenge is to identify the visual cues that distinguish those classes. Task-specific training rewards a small network for learning precisely these distinctions. This may explain why even a compact classifier retained an advantage over Astra, whereas specialization in medicine or pathology alone did not consistently confer the same benefit.
\subsection{Anatomical and Lesion Segmentation}

Perhaps the most surprising finding was how closely GPT-6.3 Astra approached the best specialist on spleen CT simply by generating ordered points along the organ boundary. Without task-specific fine-tuning or a bounding box, Astra achieved a Dice of 0.938 on MSD Spleen~\citep{antonelli2022medical}, just 0.032 below ResEnc-L and ahead of both UNETR and Swin UNETR transferred from BTCV (Table~\ref{tab:seg}). On BUSI-WHU, Astra outperformed three of the four baselines evaluated without localization prompts, trailing only Concept-to-Pixel. On cardiac MRI, all five specialists remained ahead.

\begin{figure*}[t]
\centering
\includegraphics[width=.81\linewidth]{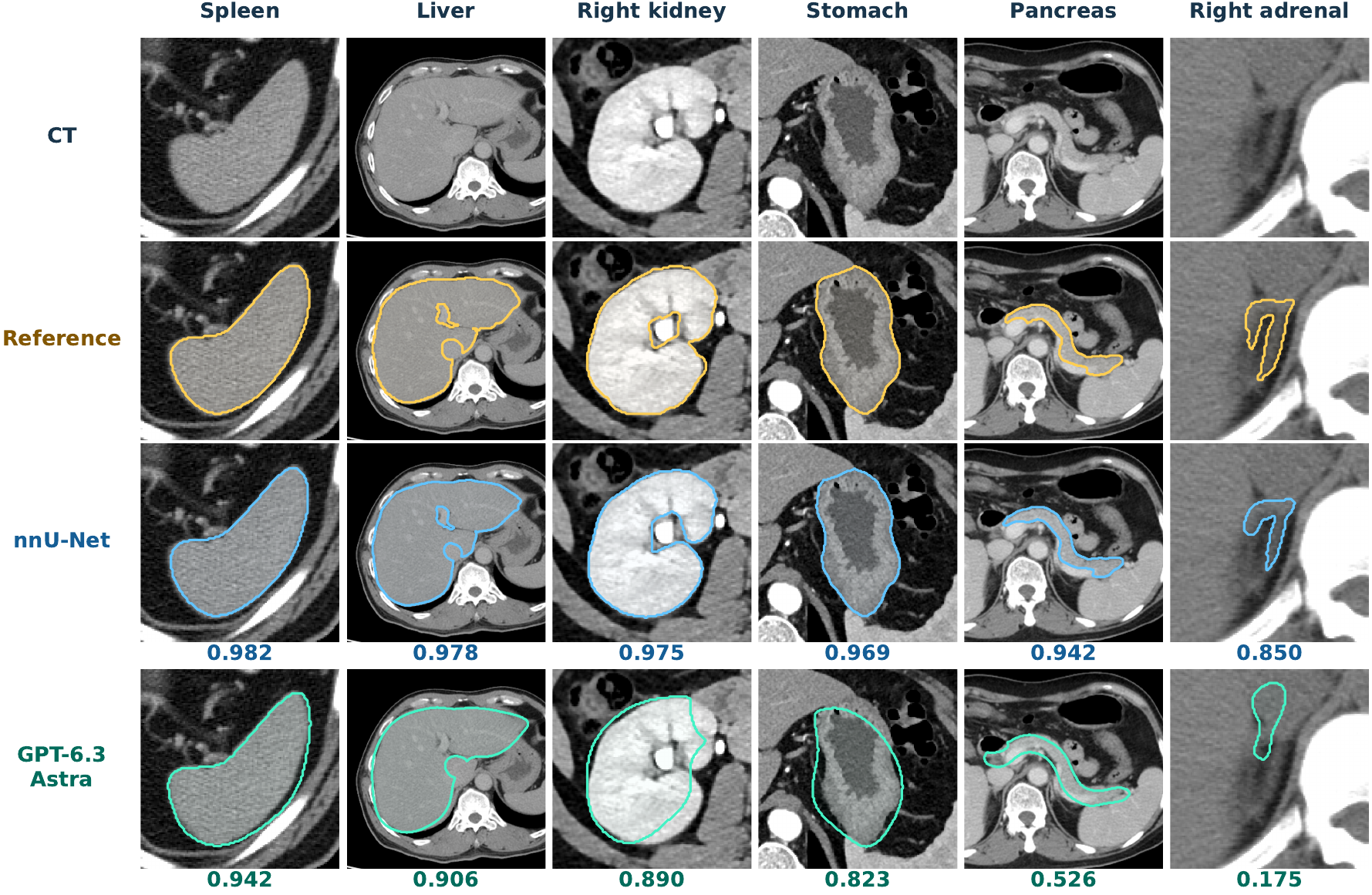}
\caption{\textbf{Zero-shot segmentation by GPT-6.3 Astra compared with nnU-Net.} For each organ, we selected the scan closest to Astra's median volumetric Dice and show the axial slice with the largest reference area. Numbers below predictions are \textbf{3D Dice} for the entire scan. Crops are identical within each column. The spleen is from MSD and the other organs are from AMOS CT.}
\label{fig:seg-examples}
\par\medskip
\begingroup
\makeatletter\def\@captype{table}\makeatother
\centering\scriptsize
\renewcommand{\arraystretch}{1.12}
\setlength{\tabcolsep}{0pt}
\newcommand{\OrganGrid}{\begin{tabular}{lr*{11}{r}r}
\toprule
\multicolumn{2}{c}{\textbf{\color{ink}AMOS CT}}&
\multicolumn{3}{c}{\textbf{\color{ink}Task-specific models}}&
\multicolumn{5}{c}{\textbf{\color{ink}Pretrained segmentation models}}&
\multicolumn{3}{c}{\textbf{\color{ink}Medical MLLMs}}&
\multicolumn{1}{c}{\textbf{\color{ink}\shortstack{General-purpose\\MLLM}}}\\
\cmidrule(lr){1-2}\cmidrule(lr){3-5}\cmidrule(lr){6-10}\cmidrule(lr){11-13}\cmidrule(lr){14-14}
Organ & Vol. (mL) & nnU-Net & Res-M & Res-L & UNETR & Swin & SegRes & Fennec & STU-L & M3D & Holo-4B & Holo-8B & \cellcolor{focus}GPT-6.3 Astra\\
\midrule
Liver & 1204.9 & 0.978 & \underline{0.979} & \textbf{0.981} & 0.854 & 0.915 & 0.947 & 0.970 & 0.963 & 0.854 & 0.957 & 0.957 & \cellcolor{teal!34}0.900\\
Stomach & 254.5 & 0.928 & \underline{0.939} & \textbf{0.945} & 0.720 & 0.664 & 0.864 & 0.913 & 0.901 & 0.667 & 0.889 & 0.883 & \cellcolor{teal!30}0.783\\
Spleen & 186.6 & 0.973 & \underline{0.974} & \textbf{0.976} & 0.841 & 0.832 & 0.916 & 0.959 & 0.951 & 0.785 & 0.937 & 0.950 & \cellcolor{teal!33}0.873\\
Left kidney & 142.9 & \underline{0.969} & \textbf{0.970} & 0.968 & 0.769 & 0.662 & 0.923 & 0.955 & 0.943 & 0.726 & 0.930 & 0.945 & \cellcolor{teal!32}0.862\\
Right kidney & 132.8 & \underline{0.971} & \underline{0.971} & \textbf{0.972} & 0.786 & 0.772 & 0.925 & 0.955 & 0.943 & 0.769 & 0.930 & 0.926 & \cellcolor{teal!33}0.878\\
Aorta & 92.2 & \textbf{0.959} & \textbf{0.959} & \textbf{0.959} & 0.754 & 0.731 & 0.909 & \underline{0.930} & 0.926 & 0.767 & 0.883 & 0.903 & \cellcolor{teal!32}0.862\\
Urinary bladder & 83.6 & 0.900 & \underline{0.917} & \textbf{0.927} & -- & -- & 0.753 & -- & 0.778 & 0.475 & 0.800 & 0.759 & \cellcolor{teal!31}0.817\\
Pancreas & 70.2 & 0.888 & \underline{0.890} & \textbf{0.894} & 0.617 & 0.508 & 0.776 & 0.840 & 0.835 & 0.533 & 0.780 & 0.796 & \cellcolor{teal!21}0.512\\
Inf. vena cava & 64.9 & \underline{0.926} & \underline{0.926} & \textbf{0.929} & 0.699 & 0.707 & 0.803 & 0.858 & 0.823 & 0.679 & 0.700 & 0.735 & \cellcolor{teal!24}0.616\\
Duodenum & 54.8 & 0.858 & \underline{0.866} & \textbf{0.872} & -- & -- & 0.626 & 0.732 & 0.705 & 0.457 & 0.649 & 0.684 & \cellcolor{teal!18}0.432\\
Prostate or uterus & 30.9 & 0.859 & \underline{0.867} & \textbf{0.868} & -- & -- & -- & -- & -- & 0.412 & 0.732 & 0.694 & \cellcolor{teal!27}0.706\\
Gallbladder & 22.3 & 0.871 & \textbf{0.887} & \underline{0.885} & 0.605 & 0.656 & 0.681 & 0.826 & 0.813 & 0.370 & 0.791 & 0.811 & \cellcolor{teal!26}0.680\\
Esophagus & 11.7 & \underline{0.876} & \underline{0.876} & \textbf{0.880} & 0.568 & 0.611 & 0.771 & 0.830 & 0.830 & 0.463 & 0.697 & 0.709 & \cellcolor{teal!23}0.563\\
Left adrenal gland & 3.6 & \underline{0.819} & \underline{0.819} & \textbf{0.825} & 0.455 & 0.464 & 0.582 & 0.745 & 0.733 & 0.274 & 0.626 & 0.633 & \cellcolor{teal!12}0.247\\
Right adrenal gland & 3.0 & 0.818 & \underline{0.819} & \textbf{0.825} & 0.511 & 0.536 & 0.628 & 0.727 & 0.724 & 0.315 & 0.617 & 0.652 & \cellcolor{teal!10}0.179\\
\midrule
Mean (12 shared) &  & 0.914 & \underline{0.917} & \textbf{0.920} & 0.682 & 0.671 & 0.810 & 0.876 & 0.865 & 0.600 & 0.812 & 0.825 & \cellcolor{teal!26}0.663\\
Mean (all 15) &  & 0.906 & \underline{0.911} & \textbf{0.914} & -- & -- & -- & -- & -- & 0.570 & 0.795 & 0.803 & \cellcolor{teal!26}0.661\\
\bottomrule
\end{tabular}}
\sbox0{\OrganGrid}
\setlength{\tabcolsep}{\dimexpr(\linewidth-\wd0)/28\relax}
\OrganGrid
\caption{\textbf{Organ segmentation on AMOS CT (Dice $\uparrow$).} Organs are sorted by median reference volume. Darker teal indicates higher Dice. Bold and underline mark the two highest distinct rounded scores. The shared mean covers rows without dashes (unsupported labels). We transferred UNETR and Swin UNETR (Swin) from BTCV and SegResNet (SegRes), FennecSeg (Fennec) and STU-Net-L (STU-L) from TotalSegmentator to AMOS without fine-tuning. Res-M/L denote ResEnc-M/L and Holo denotes HoloCT.}
\label{tab:amos-main}
\endgroup
\end{figure*}

\paragraph{How does segmentation accuracy vary with target size?}
On AMOS CT~\citep{ji2022amos}, Astra outperformed both transferred transformers on half of the shared organs, including the spleen and both kidneys. Yet its errors on smaller structures, particularly the adrenal glands, outweighed these gains (Table~\ref{tab:amos-main}). Across organs, Astra's mean Dice correlated strongly with median reference volume (Spearman $\rho=0.843$). The weaker association within individual organs suggests that size explains only part of this variation. In Figure~\ref{fig:seg-examples}, for example, Astra closely followed the liver boundary but extended the pancreatic contour beyond the reference and misplaced the right adrenal gland.

To examine size without comparing different organs, we grouped MSD Pancreas scans by total mass volume. Astra's mean Dice rose from 0.118 in the smallest quartile to 0.584 in the largest (Figure~\ref{fig:mass}). The gap to nnU-Net~\citep{isensee2021nnu} peaked in the second quartile (0.277) and fell to 0.039 in the fourth. Complete misses alone cannot explain the gap for small masses. On the 28 scans in the smallest quartile where both predictions overlapped the reference, Astra averaged 0.187 Dice and nnU-Net averaged 0.530.

\par\smallskip\noindent\begin{minipage}{\linewidth}
\captionsetup{type=figure}
\centering
\includegraphics[width=\linewidth]{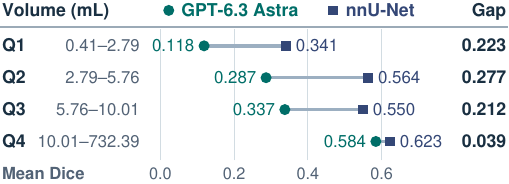}
\caption{\textbf{Pancreatic mass segmentation on MSD.} Each quartile contains 62 CT scans ranked by total reference mass volume. Gaps use unrounded mean Dice (nnU-Net minus Astra).}
\label{fig:mass}
\end{minipage}\par\smallskip

\subsection{Generalization to Private Clinical Data}

Public benchmarks may have appeared in model pretraining data. To assess whether GPT-6.3 Astra's segmentation ability generalizes beyond these benchmarks, we evaluated it on 380 previously unreleased cine cardiac MRI volumes from 14 patients. Whereas ACDC provides annotations at end-diastole and end-systole, this private cohort covers the full cardiac cycle. Astra segmented each of the 20 or 30 phases per patient independently.

\begin{figure*}[!t]
\centering
\includegraphics[width=\linewidth]{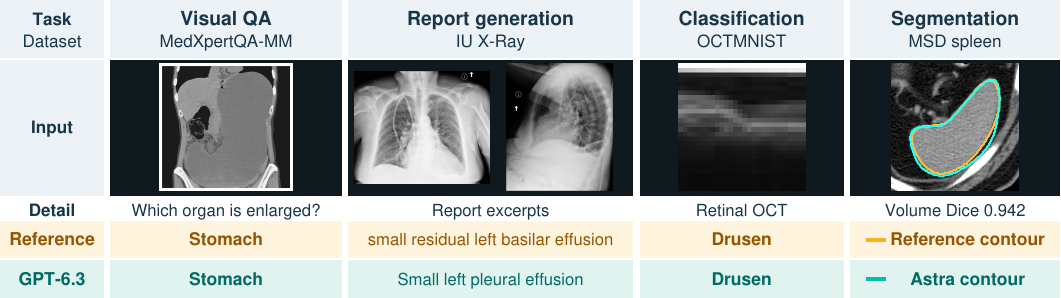}
\caption{\textbf{Selected examples of successful predictions across four tasks.} Gold and teal denote the reference and GPT-6.3 Astra, respectively. We abbreviate the question and quote one finding from each report. The spleen contours show a cropped CT slice, while Dice covers the full volume.}
\label{fig:cases}
\end{figure*}

Without fine-tuning on this cohort, Astra achieved a mean Dice of 0.796 (Table~\ref{tab:private-cine}), compared with 0.836 on ACDC. The two cohorts differ in phase coverage and scoring. On the private cohort, Astra outperformed MONAI U-Net and achieved a mean Dice close to that of CineMA, while the nnU-Net models and K-PRISM retained a clear advantage.

Astra came closest to 3D nnU-Net on the left ventricular cavity and fell furthest behind on the thinner myocardial wall. Together with the abdominal CT results, these findings show that Astra can generate accurate contours for some anatomical structures even on previously unreleased clinical images. Its ability to follow fine boundaries remains more limited, particularly when segmentation requires tracing both the inner and outer surfaces of a thin structure.

\begin{table}[!t]
\centering\footnotesize
\renewcommand{\arraystretch}{1.12}
\setlength{\tabcolsep}{0pt}
\newcommand{\CardiacGrid}{\begin{tabular}{lrrrr}
\toprule
\textbf{\color{ink}Model} & \textbf{\color{ink}RV} & \textbf{\color{ink}MYO} & \textbf{\color{ink}LV} & \textbf{\color{ink}Mean}\\
\midrule
3D nnU-Net & \textbf{0.881} & \textbf{0.831} & \textbf{0.947} & \textbf{0.886} \\
ResEnc-M & 0.880 & 0.830 & \textbf{0.947} & \textbf{0.886} \\
ResEnc-L & 0.878 & 0.825 & 0.943 & 0.882 \\
K-PRISM & 0.841 & 0.827 & 0.932 & 0.867 \\
CineMA & 0.716 & 0.784 & 0.898 & 0.799 \\
MONAI U-Net & 0.673 & 0.674 & 0.792 & 0.713 \\
\midrule
\rowcolor{focus}
GPT-6.3 Astra & 0.790 & 0.714 & 0.885 & 0.796 \\
\bottomrule
\end{tabular}}
\sbox0{\CardiacGrid}
\setlength{\tabcolsep}{\dimexpr(\linewidth-\wd0)/10\relax}
\CardiacGrid
\caption{\textbf{Private cine cardiac MRI segmentation (Dice~$\uparrow$).} RV and LV denote the right and left ventricular cavities. MYO denotes the left ventricular myocardium. Each patient and structure contributes equally to the mean. Bold marks the highest score per column at three decimals.}
\label{tab:private-cine}
\end{table}
\section{Discussion}
GPT-6.3 Astra showed its clearest advantage in answering medical questions about still images. Its strong performance from text alone and the additional gains from images suggest that it draws on both textual reasoning and visual evidence. In chest radiograph reports, Astra captured clinical findings more reliably than their precise anatomical relationships. Perhaps most surprisingly, its abilities extended to generating contours that rivaled specialist predictions for some large organs (Figure~\ref{fig:cases}). Yet even compact classifiers consistently outperformed Astra on seemingly simpler tasks. This contrast suggests that learning the subtle visual distinctions between predefined classes can still give a specialist an advantage over a model with broad medical knowledge.

\paragraph{Limitations.}
We cannot rule out prior exposure to public benchmarks or disentangle medical knowledge, textual clues and recall in answers given without images. Differences in inference budgets and image presentation also complicate comparisons, especially when we rely on published scores. Moreover, our selection of baseline models and inference configurations was not exhaustive. Alternative checkpoints, preprocessing strategies, and inference parameters may yield better performance on individual datasets. On MSD and AMOS CT, we evaluated some segmentation models without fine-tuning on the target dataset, whereas nnU-Net was trained on other folds of that dataset. Its advantage may therefore partly reflect access to target-domain training data. Finally, the private MRI cohort spans the cardiac cycle but includes only 14 patients, limiting generalization across patients and hospitals.

\paragraph{Looking ahead.}
As medical imaging researchers, we find these results both exciting and humbling. Tasks that have traditionally required months of data collection, expert annotation, and dedicated model development can now, in some cases, be performed remarkably well with a simple natural language instruction. Although substantial performance gaps remain, there is little reason to believe that these gaps will persist indefinitely. As general-purpose models continue to advance, they may fundamentally reshape how medical imaging systems are developed, shifting research efforts from building individual models for each task toward understanding, adapting, and validating a shared intelligence across clinical applications. For a field that has spent decades developing increasingly specialized solutions, this prospect is as unsettling as it is exciting.

\section{Conclusion}
GPT-6.3 Astra has demonstrated remarkable capabilities across medical imaging, already rivaling the strongest specialist models in our evaluation on selected tasks. Seeing these capabilities emerge in a single general-purpose model without task-specific fine-tuning has led us to question a premise that has long guided our own research.

Does GPT-6.3 Astra end the era of task-specific models in medical imaging? Not yet. But for the first time, we find ourselves seriously contemplating a future in which the answer might be yes.

\clearpage
\bibliographystyle{paperrefs}
\bibliography{references}
\appendix
\begin{table*}[p]
\centering\footnotesize
\setlength{\tabcolsep}{2pt}
\renewcommand{\arraystretch}{1.01}
\newcommand{\ModelGroup}[1]{\rowcolor{focus}\multicolumn{3}{l}{\textbf{\color{ink}#1}}\\}
\begin{tabular}{@{}>{\raggedright\arraybackslash}p{.245\linewidth}>{\raggedright\arraybackslash}p{.235\linewidth}>{\raggedright\arraybackslash}p{\dimexpr.52\linewidth-8pt\relax}@{}}
\toprule
\textbf{Model} & \textbf{Reference} & \textbf{Evaluation datasets}\\
\midrule
\ModelGroup{Task-specific models (20)}
ResNet-18 (28, 224 px) & \citealt{he2016deep} & MedMNIST\\
ResNet-50 (28, 224 px) & \citealt{he2016deep} & MedMNIST\\
CXRMate (two views) & \citealt{nicolson2024longitudinal} & IU X-Ray\\
3D ViT + Asclepius-Llama3-8B & \href{https://arxiv.org/pdf/2410.08588}{Li et al. 2024} & AMOS-MM\\
AMOS-MM-Solution & \href{https://papers.miccai.org/miccai-2025/0316-Paper2261.html}{Baharoon et al. 2025} & AMOS-MM\\
M3 (version 3) & \href{https://doi.org/10.1093/bjrai/ubaf011}{Hosseini et al. 2025} & AMOS-MM\\
nnU-Net & \citealt{isensee2021nnu} & MSD Pancreas, MSD Spleen, AMOS CT, ACDC, Private cardiac MRI\\
ResEnc-M & \citealt{isensee2024nnu} & MSD Pancreas, MSD Spleen, AMOS CT, ACDC, Private cardiac MRI\\
ResEnc-L & \citealt{isensee2024nnu} & MSD Pancreas, MSD Spleen, AMOS CT, ACDC, Private cardiac MRI\\
UNETR & \citealt{hatamizadeh2022unetr} & MSD Pancreas, MSD Spleen, AMOS CT\\
Swin UNETR & \citealt{hatamizadeh2021swin} & MSD Pancreas, MSD Spleen, AMOS CT\\
STU-Net-L & \citealt{huang2023stunetscalabletransferablemedical} & AMOS CT\\
TotalSegmentator & \citealt{wasserthal2023totalsegmentator} & MSD Pancreas\\
FennecSeg & \citealt{mokhtari2026fennecseg} & AMOS CT\\
MONAI SegResNet & \citealt{myronenko20183d} & AMOS CT\\
MONAI U-Net & \citealt{ronneberger2015u} & ACDC, Private cardiac MRI\\
U-Net++ & \citealt{zhou2018unet++} & BUSI-WHU\\
GMS & \citealt{huo2025generative} & BUSI-WHU\\
Concept-to-Pixel & \citealt{chen2026concept} & BUSI-WHU\\
YOLO26n-seg & \citealt{jocher2026ultralytics} & BUSI-WHU\\
\ModelGroup{Medical foundation models (6)}
BiomedCLIP & \citealt{zhang2023biomedclip} & MedMNIST\\
PLIP & \citealt{huang2023visual} & PathMNIST\\
QuiltNet & \citealt{ikezogwo2023quilt} & PathMNIST\\
CineMA & \citealt{fu2025versatile} & ACDC, Private cardiac MRI\\
K-PRISM & \citealt{guo2026k} & Private cardiac MRI\\
SegVol & \citealt{du2024segvol} & MSD Pancreas\\
\ModelGroup{Medical MLLMs (15)}
Hulu-Med-7B & \citealt{jiang2025hulu} & MedXpertQA-MM\\
Hulu-Med-32B & \citealt{jiang2025hulu} & MedFrameQA\\
Lingshu-7B & \citealt{xu2025lingshu} & MedXpertQA-MM, IU X-Ray, MedMNIST\\
Lingshu-32B & \citealt{xu2025lingshu} & MedThinkVQA, MedFrameQA\\
MedMO-8B-Next & \citealt{deria2026medmo} & MedXpertQA-MM, IU X-Ray\\
MedGemma 1.5-4B & \citealt{sellergren2026medgemma} & MedXpertQA-MM, MedThinkVQA, IU X-Ray, MedMNIST (except ChestMNIST)\\
MedGemma 2-E4B & \href{https://huggingface.co/google/medgemma-2-E4B-it}{Google model card} & MedXpertQA-MM, IU X-Ray, MedMNIST (except ChestMNIST)\\
MedGemma 27B & \citealt{sellergren2025medgemma} & MedXpertQA-MM, MedThinkVQA, MedFrameQA, IU X-Ray, MedMNIST (except ChestMNIST)\\
ClinFusion-8B & \citealt{yuan2026clinfusion} & MedFrameQA\\
ClinFusion-32B & \citealt{yuan2026clinfusion} & MedFrameQA\\
CheXagent-8B & \citealt{chen2024vision} & IU X-Ray, ChestMNIST, PneumoniaMNIST\\
CheXOne & \citealt{zhang2026reasoning} & IU X-Ray\\
HoloCT-4B & \citealt{xie20263d} & AMOS CT\\
HoloCT-8B & \citealt{xie20263d} & AMOS CT\\
M3D-LaMed-4B & \citealt{bai2024m3d} & AMOS CT\\
\bottomrule
\end{tabular}
\caption{\textbf{Baselines across the four tasks.} Each row represents one model variant. MedMNIST denotes all nine datasets in Table~\ref{tab:overview} unless indicated. MSD denotes the Medical Segmentation Decathlon. Table~\ref{tab:qa} also includes published results for Claude Opus 4.6, GPT-5.2, Gemini 3 Pro, Gemini 3 Flash and Qwen3.5-397B-A17B~\citep{yao2026medical,yuan2026clinfusion}. For anatomical grounding in cardiac MRI, see \citet{guo2026learning}.}
\label{tab:modelmap}
\end{table*}
\clearpage
\section{Evaluation Metrics and Aggregation}
\label{sec:audit}

\paragraph{Multimodal question answering.}
We report accuracy as the percentage of questions answered correctly, counting invalid responses as errors.

\paragraph{Radiology report generation.}
On IU X-Ray, we measured both wording and clinical content. For lexical metrics, we lowercased reports and retained alphanumeric tokens. \textbf{BLEU-4} combines the geometric mean of clipped 1- to 4-gram precisions with a penalty for overly short reports. We computed it over the full corpus on a 0--100 scale. \textbf{ROUGE-L} measures how much of the reference appears in the same order, allowing gaps. For each report pair, we divided twice the length of the longest common subsequence by the sum of the two report lengths, then averaged across studies.

\textbf{CheXbert micro-F1} measures agreement on the presence of 12 clinical findings. We counted only positive labels and excluded \emph{Support Devices} and \emph{No Finding}. We pooled true positives (TP), false positives (FP) and false negatives (FN) across findings and studies before computing
\[
  F_1 = \frac{2\,\mathrm{TP}}
  {2\,\mathrm{TP}+\mathrm{FP}+\mathrm{FN}}.
\]
\textbf{Full RadGraph F1} also evaluates how reports link findings to anatomy. We matched entities by text and label. For linked entities, we additionally required the relation type and target text to match. We computed F1 for each report pair and averaged across studies.

On AMOS-MM, \textbf{GREEN} compares the generated and reference findings. For each scan, the \href{https://github.com/bowang-lab/AMOS-MM-Solution/tree/5bc1eebdaaf054f4d947f18daea2d23c0215fad9}{released scoring procedure} counts matched findings $M$ and clinically significant errors $E$. For $M>0$, the score is
\[
  \mathrm{GREEN}=\frac{M}{M+E}.
\]
We assigned zero when no findings matched or the evaluation could not be parsed. We averaged scores over the 399 scans with nonempty reference findings.

\newpage
\paragraph{Image classification.}
The area under the receiver operating characteristic curve (\textbf{AUROC}) measures how well a model ranks positive images above negative ones across decision thresholds. For a randomly drawn positive and negative image with scores $s_+$ and $s_-$, respectively,
\[
  \mathrm{AUROC} = \Pr(s_+>s_-)
  + 0.5\,\Pr(s_+=s_-).
\]
An AUROC of 0.5 indicates chance-level ranking and 1 indicates perfect separation. We report binary AUROC for two-class tasks. For multiclass tasks, we averaged one-vs-rest AUROCs across classes. For multilabel tasks, we averaged binary AUROCs across labels. Both averages give each class or label equal weight.

\paragraph{Segmentation.}
The \textbf{Dice coefficient} measures spatial overlap between a predicted mask $P$ and a reference mask $R$ on the original image grid.
\[
  \mathrm{Dice}(P,R)=\frac{2|P\cap R|}{|P|+|R|}.
\]
Here $|\cdot|$ counts pixels in 2D or voxels in 3D. A score of 1 indicates identical masks and 0 indicates no overlap for a nonempty reference.

On AMOS CT, we averaged Dice for each organ over scans in which it was present in the reference, then weighted organs equally. To assess the association with organ size, we computed Spearman's rank correlation between median reference volume and mean Dice across organs. On BUSI-WHU, we first averaged scores within each patient group.

For private cardiac MRI, we summed the intersection and mask volumes across all phases before computing Dice for each patient and structure. We then averaged equally across the three structures and across patients, giving patients with different numbers of phases the same weight.
\clearpage
\section{GPT-6.3 Astra Inference Protocol}

\subsection{General Inference Settings}
We evaluated GPT-6.3 Astra in a zero-shot setting with reasoning effort set to high. We used the same underlying model across all four tasks without task-specific fine-tuning, in-context demonstrations, or additional trainable components. Each inference request contained task-specific instructions and the corresponding visual inputs. We instructed the model to rely exclusively on the supplied information and prohibited the use of external tools, web searches, and additional agents. Reference annotations were withheld throughout inference. We stored model responses before associating them with reference annotations for evaluation. We also used OpenAI Codex to help develop evaluation scripts, check results, prepare figures, and draft and edit the manuscript.

\subsection{Task-Specific Prompts and Input Preparation}
\paragraph{Multimodal question answering.}
We supplied the original medical images in their prescribed order, together with the clinical context, question, and answer choices. We instructed Astra to select the most appropriate answer and return a single uppercase letter without explanation. Responses that could not be mapped to a valid option were counted as incorrect. For the visual ablations, we removed the images or replaced them with images from a different question.

\paragraph{Radiology report generation.}
For chest radiographs, we provided both available views of each study and instructed Astra to generate a concise report describing the visible findings. For abdominal CT, we uniformly sampled 64 axial slices from each volume in superior-to-inferior order. We applied a soft-tissue window with a center of 65 HU and a width of 400 HU, resized each slice to \(320\times320\) pixels, and arranged the slices into four \(4\times4\) image grids. Astra was instructed to generate a structured report containing separate Findings and Impression sections.

\paragraph{Image classification.}
We enlarged the original \(28\times28\) MedMNIST images to \(112\times112\) pixels using nearest-neighbor interpolation and arranged them into numbered grids containing up to 52 images each. We provided the class definitions and instructed Astra to classify each image independently. The model returned integer-valued confidence scores between 0 and 100 in a predefined class order using JSON. For mutually exclusive classes, we normalized the scores to sum to one. For multilabel classification, we retained independent probabilities for each finding.

\subsection{Generative Medical Image Segmentation}

\paragraph{Contour generation.}
We formulated medical image segmentation as a coordinate generation task. Given an image or an ordered sequence of image slices, GPT-6.3 Astra was instructed to identify the target anatomical structures or lesions and generate ordered sequences of two-dimensional coordinates describing their boundaries. The model received no reference masks, bounding boxes, foreground points, or annotated examples. All segmentation masks were subsequently constructed from the generated coordinates using a deterministic procedure without additional learned components.

\paragraph{Image preparation.}
For abdominal CT segmentation, we presented all axial slices in superior-to-inferior order using a soft-tissue window centered at 65 HU with a width of 350 HU. Each slice was displayed within a \(512\times512\) image field, with a numbered coordinate grid at 64-pixel intervals. We arranged consecutive slices into \(3\times3\) grids and assigned each slice a unique identifier. For longer volumes, we divided the sequence into contiguous groups and included up to two neighboring slices on either side for anatomical context. Unlike report generation, segmentation covered the complete volume without through-plane subsampling.

For breast ultrasound, we preserved the original aspect ratio when resizing images and applied zero padding to obtain square image fields. For cardiac MRI, we arranged consecutive short-axis slices into \(2\times2\) grids. We provided both annotated cardiac phases jointly for ACDC and processed each cardiac phase independently for the private cohort.

\paragraph{Output representation.}
For multi-organ CT segmentation, Astra returned a JSON array containing one entry for each predicted connected component. Each entry followed the format
\[
[s,c,x_1,y_1,x_2,y_2,\ldots,x_K,y_K],
\]
where \(s\) denotes the slice identifier, \(c\) denotes the anatomical class, and \((x_k,y_k)\) denotes the \(k\)-th boundary vertex. We requested approximately 8--18 vertices per contour, allowing fewer vertices for small structures. For pancreatic segmentation, we requested 8--24 vertices and generated separate contours for the whole pancreas and pancreatic masses. Structures absent from a slice were represented by empty predictions.

\paragraph{Coordinate mapping and mask reconstruction.}
We mapped the generated coordinates from the displayed image field back to the original image grid by reversing the resizing and padding operations. For an original image of width \(W\) and height \(H\), resized to \(w\times h\) with padding offsets \((p_x,p_y)\), the corresponding original coordinates were computed as
\[
x'=\left(x-p_x+\frac{1}{2}\right)\frac{W}{w}
-\frac{1}{2},
\]
\[
y'=\left(y-p_y+\frac{1}{2}\right)\frac{H}{h}
-\frac{1}{2}.
\]
We clipped the mapped coordinates to the original image bounds and fitted a periodic cubic spline through the ordered vertices of each contour. We sampled each closed curve at 1,024 intervals and rasterized its interior using the even--odd filling rule at pixel centers.

\paragraph{Volumetric reconstruction.}
We reconstructed three-dimensional segmentation masks by stacking the rasterized predictions in their original slice order and restoring the spatial orientation of the source volume. We preserved the original voxel spacing and spatial metadata. Each slice was explicitly delineated by Astra, and we performed no interpolation between slices or subsequent refinement using a trained segmentation network.

\paragraph{Cardiac segmentation.}
For cardiac MRI, we instructed Astra to generate three contours per slice corresponding to the right ventricular cavity, the left ventricular epicardial boundary, and the left ventricular cavity. We reconstructed the myocardium as the region enclosed by the epicardial boundary after removing the left ventricular cavity. For the private cohort, we used a central \(384\times384\) field of view from each \(512\times512\) image and mapped the resulting masks back to their original spatial extent.
\onecolumn
\subsection{Representative Prompt and Model Output}
\label{sec:spleen-example}

\begin{figure}[!ht]
\centering
\includegraphics[width=\linewidth]{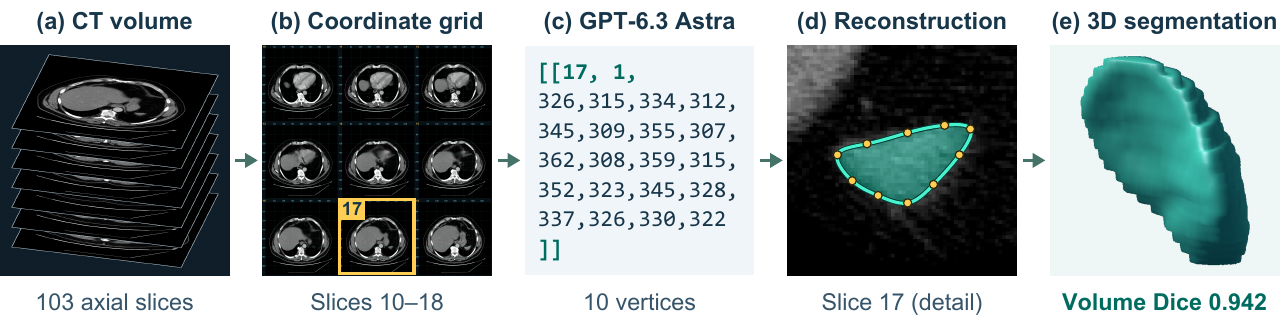}
\caption{\textbf{From CT slices to a three-dimensional spleen mask.}
(a) Selected slices from the 103-slice scan.
(b) One of the grids supplied to Astra. We highlight slice 17 in gold for illustration.
(c) Astra's JSON output for this slice.
(d) The ten predicted vertices (gold), the periodic cubic spline and its filled interior (teal) on an enlarged crop.
(e) The predicted spleen reconstructed from the full response. Dice measures overlap with the reference mask across the entire volume.}
\label{fig:spleen-pipeline}
\end{figure}

Figure~\ref{fig:spleen-pipeline} shows how we converted Astra's first predicted contour on slice~17 into a mask. Figure~\ref{fig:cases} shows slice~26 of the same MSD Spleen scan.

\paragraph{Input prompt (excerpt).}
\begin{quote}
\raggedright
The amber number is the panel ID. Within each square field, coordinates are x right and y down from 0 through 511, grid every 64 pixels, including any black margins. Use grid labels to locate the true boundary.

\medskip\noindent
Axial CT in superior-to-inferior order. Patient right is on screen left. Soft tissue window 65/350 HU. Trace each visible structure on every slice numbered 1 to 103 inclusive. Any other panels are context only. Consider continuity across slices and laterality. Avoid overlap. Classes: 1 spleen.

\medskip\noindent
Return a compact JSON array only. Each item is a flat integer list \texttt{[panel\_id,class\_id,x1,y1,x2,y2,x3,y3,...]} for one closed contour in perimeter order. Use 8-18 vertices for detailed boundaries, fewer for small structures. No repeated start vertex. Separate disconnected components with separate items. Contours will be closed with periodic cubic splines. Omit absent structures. Do not skip slices with visible structures or approximate with boxes or circles. No prose.
\end{quote}

\paragraph{GPT-6.3 Astra output (excerpt).}
\mbox{}\par\smallskip
\noindent
\begin{minipage}[c]{.49\linewidth}
\setlength{\fboxsep}{8pt}\colorbox{focus}{\begin{minipage}{\dimexpr\linewidth-2\fboxsep\relax}
\small\bfseries\ttfamily\color{ink}\raggedright
\noindent [\\
\hspace*{1em}[17, 1,\\
\hspace*{1.5em}326,315, 334,312, 345,309, 355,307,\\
\hspace*{1.5em}362,308, 359,315, 352,323, 345,328,\\
\hspace*{1.5em}337,326, 330,322]\\
]
\end{minipage}}
\end{minipage}\hfill
\begin{minipage}[c]{.47\linewidth}
The first two integers identify slice~17 and class~1 (spleen). The next ten coordinate pairs trace the boundary in order. Applying the same reconstruction procedure to all predicted slices yielded a volumetric Dice score of \textbf{0.942} for this case.
\end{minipage}
\end{document}